\documentclass[11pt]{article}

\usepackage[preprint]{acl}

\usepackage{times}
\usepackage{latexsym}

\usepackage[T1]{fontenc}

\usepackage[utf8]{inputenc}

\usepackage{microtype}

\usepackage{amsmath}
\usepackage{amssymb}
\usepackage{graphicx}
\usepackage{multirow}
\usepackage{rotating}

\title{Measuring the Edit, Not the Document:\\
Instruction Leakage in the Evaluation of AI Text Editing}

\author{
  Md Olid Hasan Bhuiyan \\
  University of California, Riverside \\
  \texttt{mbhui008@ucr.edu}
  \And
  Md Mahedi Hasan Rigan \\
  University of Texas, Arlington \\
  \texttt{mxr0546@mavs.uta.edu}
  \AND
  Towhidul Islam \\
  University of California, Santa Barbara \\
  \texttt{towhidul@ucsb.edu}
  \And
  G M Shahariar \\
  University of California, Riverside \\
  \texttt{gm.shahariar@email.ucr.edu}
}

\begin{document}
\maketitle
\begin{abstract}
When a language model edits a human draft, the finished document mostly reflects the human author; the change between versions is where the editor acted.
This makes edit-category prediction a measurement problem: should we represent the document or the edit, and do benchmark scores reflect the requested category or the instruction template used to generate it?
We benchmark eight stylometric, lexical, and neural representations on all $273{,}418$ GEN edits, then test template transfer with four representative systems on $47{,}449$ edits sampled across all $980$ sources, $30$ eligible templates, and $7$ categories.
Transformation representations improve category prediction by $0.033$ to $0.057$ macro-$F_1$.
Yet the standard source-disjoint evaluation repeats instruction templates across training and test.
Holding out templates cuts lexical performance roughly in half and reduces the \textsc{edit-token}--\textsc{stylometry-paired} gap from $0.304$ to $0.060$ macro-$F_1$.
Crucially, the lexical transformation gain is unchanged under this shift, and a fine-tuned pair encoder likewise outperforms its final-text counterpart.
These results show that standard evaluation overstates the apparent advantage of the evaluated lexical representations, while the edit itself carries category information that transfers beyond the benchmark's prompts.
We therefore recommend template-disjoint evaluation for AI-editing benchmarks.
\end{abstract}

\section{Introduction}

AI-assisted editing often begins with a human draft: an essay, report, or post that a model is asked to clarify, shorten, formalise, or correct.
The result is not simply machine-generated; it records a collaboration in which the human supplied most of the content and the model made a targeted intervention, a workflow now routine with instruction-tuned editors \citep{raheja2023coedit,du2022readrevise}.

This workflow creates a blind spot for analyses that ask only whether a machine was involved \citep{gehrmann2019gltr,mitchell2023detectgpt,jawahar2020automatic}, already a difficult question \citep{sadasivan2023canai}.
For edited text, the more useful question is often what the model changed: fluency, concision, structure, or something else.
Answering it treats AI-assisted writing as revision rather than as wholly human or machine-produced, with implications for provenance, academic-integrity policy, and research on human and AI revision \citep{lan2026survey}.

\begin{figure}[t]
\centering
\includegraphics[width=\columnwidth]{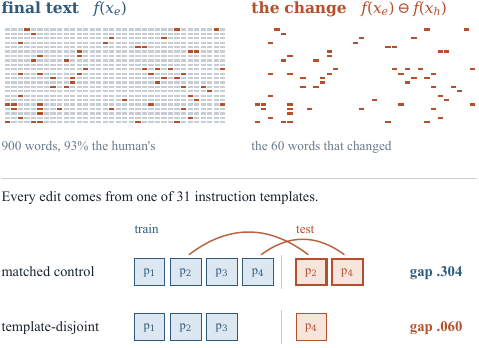}
\caption{\textbf{Top:} the editor's signal is diluted when $60$ words of a $900$-word draft change. \textbf{Bottom:} every edit comes from one of $31$ instruction templates, so the source-disjoint matched control still places templates in both training and test. The gap is the \textsc{edit-token}---\textsc{stylometry-paired} macro-$F_1$ difference.}
\label{fig:overview}
\end{figure}

Figure~\ref{fig:overview} (top) illustrates the difficulty with a $900$-word draft in which $60$ words change.
This is a schematic of signal dilution, not GEN's edit-size distribution: even its smallest within-category tercile has a median \texttt{edit\_ratio} of $45.4$.
Vocabulary, sentence length, $n$-grams, and embeddings of the finished document still largely describe its human author, diluting the editor's signal.
This may explain why stylometry that identifies AI \emph{writers} does not reliably identify AI \emph{editors} \citep{shan2026aiwriters}.

We therefore make the edit itself the object of analysis.
Given a human draft $x_{\text{human}}$ and edited version $x_{\text{edited}}$, a \emph{final-text} representation uses only $x_{\text{edited}}$, whereas a \emph{transformation} representation encodes $\Delta x=x_{\text{edited}}-x_{\text{human}}$.
Revision research has long studied aligned versions in this way \citep{daxenberger2013automatically,yang2017identifying,jiang2022arxivedits}, but it remains unclear whether transformations describe AI edits better than strong final-text representations.

AI-editing datasets introduce a second problem: they apply a fixed set of instruction templates to many documents.
A source-disjoint split separates documents but not templates, which still appear in both training and test (Figure~\ref{fig:overview}, bottom).
A classifier may therefore predict categories from template-induced surface patterns rather than transfer to a new instruction---a familiar form of shortcut learning \citep{geirhos2020shortcut,gururangan2018annotation,gorman2019standard,sogaard2021random}.

The two problems are linked: if final-text and transformation representations exploit templates differently, a standard evaluation may distort not only their scores but their comparison.
We therefore ask where edit-category information resides, what survives template-disjoint evaluation, and whether the transformation carries information beyond template familiarity.

We predict edit category on GEN \citep{shan2026aiwriters}, using all $273{,}418$ edits for the source-disjoint benchmark and $47{,}449$ edits spanning all $980$ sources, $30$ eligible templates, and $7$ categories for template transfer.
We compare eight representations under source-disjoint evaluation, then test transfer across domains, editing models, and templates.

Our contributions are threefold:
\begin{enumerate}
\itemsep0em
\item Transformation representations consistently improve macro-$F_1$ across stylometric, lexical, and neural families, including a fine-tuned $184$M-parameter encoder.

\item We introduce template-disjoint evaluation for AI-edited text. Lexical $n$-grams retain about half of their matched-control performance while stylometry remains comparatively stable, narrowing the \textsc{edit-token}---\textsc{stylometry-paired} gap from $0.304$ to $0.060$ macro-$F_1$.

\item The transformation advantage is not simply template familiarity: the lexical gain remains $+0.025$ macro-$F_1$ under template holdout, and the fine-tuned encoder shows the same pattern.
\end{enumerate}

We also audit GEN's \texttt{edit\_ratio}, identifying max-normalised character-level Levenshtein distance~\citep{Levenshtein1965BinaryCC} as the closest of seven candidates and documenting residual discrepancies in Appendix~\ref{app:ratio}.
Together, the results argue for measuring the edit and testing whether it generalises beyond a corpus's templates.

\section{Related Work}

Research on machine-generated text typically asks whether a document was produced by a language model, using likelihood-based signals \citep{gehrmann2019gltr,mitchell2023detectgpt}, supervised classifiers \citep{solaiman2019release}, or stylometric features from authorship attribution \citep{stamatatos2009survey}.
This task has proved brittle under changes in generator, domain, decoding strategy, or deliberate paraphrasing \citep{wang2024m4,dugan2024raid,krishna2023paraphrasing,sadasivan2023canai}.
Our setting is different: we assume that a model has edited a human document and ask what kind of edit it made.
Instruction-tuned editors make this setting increasingly common \citep{raheja2023coedit,du2022readrevise}, but AI-edited text is neither a conventional human-authorship problem nor a standard machine-text-detection problem.
Most directly, \citep{shan2026aiwriters} find that stylometric signals that distinguish AI writers transfer poorly to AI editors, and release the GEN corpus that we use.
They analyse the edited document itself; we ask whether the edit becomes more identifiable when it is represented as a change from the human draft.

Our framing draws on revision research, where a revision is an operation over aligned document versions rather than a property of the final version alone.
This perspective supports work on edit intentions in Wikipedia \citep{daxenberger2013automatically,yang2017identifying,faruqui2018wikiatomicedits,laban2023swipe}, scientific writing \citep{jiang2022arxivedits,ruan2024re3}, news \citep{spangher2022newsedits}, instructional text \citep{anthonio2020wikihow}, and student essays \citep{zhang2015annotation,kashefi2022argrewrite}.
Edit-intention taxonomies have also been surveyed and reconciled \citep{lan2025unit,lan2026survey}.
However, the publicly released corpora covered by \citep{lan2026survey} contain human revisions, not AI edits.
Datasets of AI-polished writing, such as APT-Eval \citep{saha2025almost} and the human-and-machine mixed-text task in SemEval-2024 \citep{wang2024semeval}, vary the amount of machine involvement but do not label the intention behind an edit.
To our knowledge, GEN is the only dataset we identify that pairs human sources with AI edits produced under labelled instructions.
It therefore lets us bring the representation tools of revision research to AI editing, while also limiting our evidence to one corpus and one instruction inventory.

Our evaluation design is motivated by work on shortcut learning and split design.
Models can exploit incidental regularities in a dataset instead of the capability that a benchmark intends to measure \citep{geirhos2020shortcut,gururangan2018annotation}, and random splits can make this problem difficult to see \citep{gorman2019standard,sogaard2021random}.
Robust machine-text-detection benchmarks already test transfer across generators and domains \citep{wang2024m4,dugan2024raid}.
AI-editing corpora introduce an additional axis: a finite set of instruction templates generates the labelled edits.
When the same template occurs in training and test data, a classifier may rely on the patterns that template tends to produce rather than on the edit category under a new template.
We therefore evaluate final-text and transformation representations under matched controls that separately hold out domains, editing models, and instruction templates.

\section{Data and Task}
\label{sec:data}

We use the AI-edited split of GEN \citep{shan2026aiwriters}, which pairs each human source document with machine-edited versions of the same text.
GEN contains $980$ source documents drawn evenly from five domains: \textsc{arxiv}, \textsc{reddit}, \textsc{story\_generation}, \textsc{wikihow}, and \textsc{wikipedia}.
Each source is edited under $31$ instruction templates, $3$ editing models (\texttt{gpt-oss-120B}, \texttt{llama3.3-70B}, and \texttt{qwen2.5-72B}), and $3$ target edit magnitudes, yielding $273{,}418$ populated combinations.

The $31$ templates realise $8$ edit categories, shown in Table~\ref{tab:corpus}.
Their uneven distribution is important for our template-held-out evaluation: a template can be withheld while its category remains represented in training only when that category has multiple templates.
Grammar and mechanics has one template, so it is excluded from these experiments.

\begin{table}[t]
\centering
\small
\begin{tabular}{lr}
\hline
\textbf{Edit category} & \textbf{Templates} \\
\hline
Adding detail              & 6 \\
Tone and style             & 6 \\
Concision                  & 5 \\
Clarity and precision      & 4 \\
Fluency and flow           & 4 \\
Paraphrasing               & 3 \\
Structure and organisation & 2 \\
Grammar and mechanics      & 1 \\
\hline
\textbf{Total}            & \textbf{31} \\
\hline
\end{tabular}
\caption{Edit categories and instruction templates in GEN. The corpus design crosses every template with every source document.}
\label{tab:corpus}
\end{table}

An instance is a pair $(x_{\text{human}}, x_{\text{edited}})$ consisting of a human draft and its AI-edited version.
Our primary task, \textsc{Category}, predicts which of the $8$ edit categories produced an edit, with a $1/K$ reference level of $0.125$.
\textsc{Model} predicts which of the $3$ editing models produced the edit and serves as a diagnostic contrast, with a reference level of $0.333$.
The instruction template is never an input or prediction target.
Instead, we hold it out to test whether a representation captures the edit category beyond the templates used to construct the corpus.
We report macro-$F_1$ throughout, which gives equal weight to categories despite their unequal number of templates.
Because categories are represented in proportion to their template counts, $1/K$ is a convention rather than a random classifier's expected macro-$F_1$; Appendix~\ref{app:impl} gives the uniform-random values, which are lower and change no comparison we draw.

\section{Methodology}
\label{sec:method}

\begin{figure*}[t]
\centering
\includegraphics[width=\textwidth]{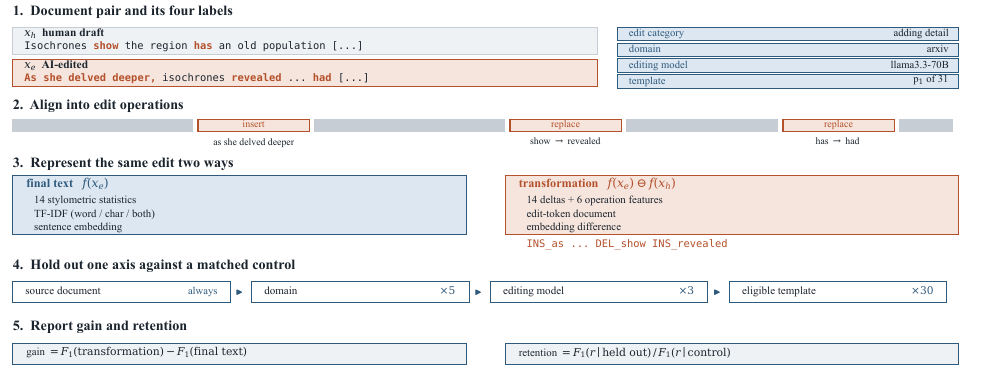}
\caption{The evaluation pipeline, traced on one \emph{adding detail} edit from \textsc{arxiv}. Steps 2--5 apply to any corpus of AI-edited text carrying the four labels in step 1. GEN contains $31$ templates, of which $30$ are eligible for template holdout.}
\label{fig:pipeline}
\end{figure*}

We compare two views of an edit across eight representations, control capacity within feature families, and evaluate representative systems under transfer.
Figure~\ref{fig:pipeline} traces the procedure.

\subsection{Representing an Edit}
\label{sec:represent}

Each instance pairs a human draft $x_h$ with its edited version $x_e$.
We compare $\phi_{\text{final}}=f(x_e)$ with $\phi_{\Delta}=f(x_e)\ominus f(x_h)$, where $\ominus$ is subtraction for numeric features and embeddings and token alignment for lexical features.
The alignment uses Levenshtein opcodes over lowercased \texttt{\textbackslash b\textbackslash w+\textbackslash b} tokens; replacements contribute source tokens as deletions and target tokens as insertions.
Transformation representations replace rather than extend final-text features, avoiding an advantage from simply receiving more features.

\paragraph{Feature families.}
Table~\ref{tab:reps} lists the eight representations.
\emph{Stylometry} uses the $14$ surface statistics of \citep{shan2026aiwriters}, spanning lexical, character, length, syntactic, and readability properties.
\textsc{stylometry-final} computes them on $x_e$; \textsc{stylometry-paired} uses their deltas plus six change features.
Six bounded statistics take raw differences; the other eight use $(f(x_e)-f(x_h))/\max(|f(x_h)|,\epsilon)$ clipped to $[-5,5]$.
The added features measure insertion and deletion shares, function-word share among changed alphabetic tokens, edit span, touched document deciles, and the positive increase in discourse connectives per sentence in $x_e$, motivated by \citep{shan2026aiwriters}.
The first five use the alignment; the connective feature compares document-level counts.
Appendix~\ref{app:features} defines all $20$ dimensions.

\emph{Lexical} representations use sublinear TF--IDF: \textsc{word} uses word unigrams and bigrams, \textsc{char} uses within-word character $n$-grams of lengths $3$--$5$, and \textsc{word+char} combines them.
\textsc{edit-token} instead represents only aligned changes as operation-tagged tokens, for example \texttt{DEL\_was DEL\_conducted INS\_yielded INS\_strong}.

\emph{Neural} representations use $384$-dimensional \texttt{all-MiniLM-L6-v2} embeddings: \textsc{final-embedding} encodes $x_e$, and \textsc{embedding-difference} subtracts $\text{enc}(x_h)$.

\begin{table}[t]
\centering
\small
\begin{tabular}{llr}
\hline
\textbf{Family} & \textbf{Representation} & \textbf{Dimensions} \\
\hline
\multicolumn{3}{l}{\emph{Describes the final text}} \\
Stylometry & \textsc{stylometry-final} & 14 \\
Lexical    & \textsc{word}             & 100{,}000 \\
Lexical    & \textsc{char}             & 150{,}000 \\
Lexical    & \textsc{word+char}        & 250{,}000 \\
Neural     & \textsc{final-embedding}  & 384 \\
\hline
\multicolumn{3}{l}{\emph{Describes the transformation}} \\
Stylometry & \textsc{stylometry-paired}     & 20 \\
Lexical    & \textsc{edit-token}            & 100{,}000 \\
Neural     & \textsc{embedding-difference}  & 384 \\
\hline
\end{tabular}
\caption{Representations of an AI edit. Lexical dimensions are vocabulary caps reached in every training fold; transformation gains are compared within feature families.}
\label{tab:reps}
\end{table}

\paragraph{Comparison controls.}
Because dimensions and estimators differ across families, transformation gain is measured only within families; the cross-family gap in Section~\ref{sec:leak} is descriptive.
Within each contrast, the estimator is fixed: sparse features use a linear SVM, stylometry uses logistic regression after median imputation with missingness indicators and standardisation, and embeddings use logistic regression directly; all classifiers use balanced class weights.
No stylometric values are missing, so the indicators add no columns.
The neural pair is dimension-matched, while \textsc{word} and \textsc{edit-token} share a $100{,}000$-feature cap, unigram and bigram features, sublinear TF--IDF, and the same classifier.
Their tokenisation and frequency filters differ by representation (Appendix~\ref{app:impl}); \textsc{edit-token} also has fewer features than \textsc{char} and \textsc{word+char}.

\subsection{Leakage-Controlled Evaluation}
\label{sec:eval}

\paragraph{Splits and transfer settings.}
GEN contains $273{,}418$ edits from $980$ source documents, with up to $279$ edits per source.
Because edits from one source share author, topic, register, and vocabulary, we treat source documents as the independent clusters.
Our baseline is domain-stratified, source-disjoint five-fold cross-validation, keeping each document and all its edits in one partition.

We test transfer across domain (train on four, test on one), editing model (train on two, test on one), and instruction template (train without one template, test on it).
Template holdout rotates over $30$ eligible templates; the single-template grammar category is excluded, leaving $7$ categories and a $1/K$ reference of $.143$.
For tractability, we sample $50$ edits per source with a fixed seed, cycling over category-template combinations.
This yields $49{,}000$ rows, or $47{,}449$ after excluding grammar, while retaining all $980$ sources.

\paragraph{Matched controls.}
The domain control uses five source-disjoint folds over the full corpus; the one-template control uses three over the $47{,}449$-edit subset and scores the same pooled rows and labels without withholding templates.
The simultaneous holdout in Section~\ref{sec:crossencoder} instead matches training size by within-category subsampling under the same source partition.
Here, \emph{leakage} means performance from template-specific regularities that fails to transfer to another template for the same category.
The matched-control gap measures template dependence, including genuine operational differences between templates.
Editing-model transfer has no matched control because holding out a model changes training composition, so we report paired representation gains on identical test rows.
All preprocessing and classifiers are fitted only on training data; we verify source disjointness and, for template holdout, template absence and category presence in training.

\paragraph{Metrics and uncertainty.}
For a representation $r$ under shift $s$, \emph{retention} is the fraction of matched-control performance that survives the shift:
\begin{equation}
R(r,s) = \frac{F_1^{\mathrm{macro}}(r \mid s)}{F_1^{\mathrm{macro}}(r \mid \mathrm{control})}.
\end{equation}
For a final-text and transformation pair, \emph{gain} is their macro-$F_1$ difference on identical test rows.
Retention measures sensitivity to shift; gain measures the value of the transformation, and the two need not move together.
Uncertainty uses percentile intervals from $2{,}000$ source-cluster bootstrap resamples, implemented by reweighting per-source confusion tensors \citep{cameron2008bootstrap}.

\section{Evaluation Results}
\label{sec:results}

We report five experiments, all on GEN and all evaluated with the controls of Section~\ref{sec:eval}.
Section~\ref{sec:contrast} asks whether describing the transformation beats describing the finished text at all.
Sections~\ref{sec:leak} and~\ref{sec:crossencoder} hold out the instruction template and ask how much accuracy survives, first for the inexpensive representations and then for a fine-tuned encoder; Section~\ref{sec:rq3} asks whether the transformation \emph{advantage}, rather than the absolute score, is itself template-invariant; and Section~\ref{sec:robust} collects the remaining transfer axes.
Throughout, scores are macro-$F_1$ and, unless noted otherwise, intervals are $95\%$ source-cluster bootstrap intervals over $2{,}000$ replicates.

\subsection{Final Text versus Transformation}
\label{sec:contrast}

\begin{table}[t]
\centering\small
\setlength{\tabcolsep}{4pt}
\begin{tabular}{@{}lcc@{}}
\hline
\textbf{Contrast (final $\to$ change)} & \textbf{Category} & \textbf{Model} \\
\hline
\textsc{stylometry-final} $\to$ \textsc{paired} & $+.057^{*}$ & $+.032^{*}$ \\
\textsc{word} $\to$ \textsc{edit-token} & $+.033^{*}$ & $+.001$ \\
\textsc{char} $\to$ \textsc{edit-token} & $+.054^{*}$ & $-.008^{*}$ \\
\textsc{word+char} $\to$ \textsc{edit-token} & $+.033^{*}$ & $+.005^{*}$ \\
\textsc{final-emb.} $\to$ \textsc{emb.-difference} & $+.057^{*}$ & $+.033^{*}$ \\
\hline
\end{tabular}
\caption{Paired gains in macro-$F_1$ from replacing a final-text representation with its transformation counterpart. $^{*}$ marks a $95\%$ interval excluding zero.}
\label{tab:gains}
\end{table}

Table~\ref{tab:benchmark} compares final-text and transformation representations under source-disjoint cross-validation on the full corpus.
For \textsc{Category}, every transformation representation outperforms its final-text counterpart, with paired gains of $+0.033$ to $+0.057$ macro-$F_1$ and bootstrap intervals excluding zero (Table~\ref{tab:gains}). 
The result holds across hand-crafted stylometry, sparse lexical features, and sentence embeddings, making it unlikely to be an artefact of one particular feature design.

\begin{table}[t]
\centering\small
\setlength{\tabcolsep}{5pt}
\begin{tabular}{@{}lcc@{}}
\hline
\textbf{Representation} & \textbf{Category} & \textbf{Model} \\
\hline
\multicolumn{3}{@{}l}{\textit{describes the final text}} \\
\quad \textsc{stylometry-final} & .265 & .665 \\
\quad \textsc{word} & .616 & .791 \\
\quad \textsc{char} & .595 & \textbf{.800} \\
\quad \textsc{word+char} & .616 & .787 \\
\quad \textsc{final-embedding} & .349 & .689 \\[2pt]
\multicolumn{3}{@{}l}{\textit{describes the change}} \\
\quad \textsc{stylometry-paired} & .322 & .697 \\
\quad \textsc{edit-token} & \textbf{.649} & .792 \\
\quad \textsc{embedding-difference} & .406 & .722 \\
\hline
\end{tabular}
\caption{Macro-$F_1$ under source-disjoint five-fold cross-validation on all $273{,}418$ edits. The $1/K$ reference levels are $.125$ for \textsc{Category} and $.333$ for \textsc{Model}.}
\label{tab:benchmark}
\end{table}

The contrast is mixed on \textsc{Model}, which identifies the editing system rather than the requested edit.
Three of the five transformation gains are significantly positive, one is inconclusive, and the only significant reversal is the character-$n$-gram comparison, where representing the transformation costs $0.008$ macro-$F_1$.
This reversal is consistent with character-level signals of editor identity being distributed throughout the finished document, while the positive stylometric and embedding gains show that the changed portions also carry model-specific information.
\subsection{Template-Disjoint Evaluation}
\label{sec:leak}

\subsubsection{Aggregate Transfer}
Domain and instruction-template holdout behave differently.
Holding out a domain costs every representation roughly one tenth of its score, with retention from $87.5\%$ to $92.5\%$, no systematic separation between families, and the same ordering of representations in every domain (Table~\ref{tab:domains}).
The spread across domains is wider for the lexical representation ($.106$) than for the stylometric one ($.072$), which is consistent with lexical features relying more on surface regularities that differ by genre.

Template holdout produces a different pattern (Table~\ref{tab:prompt}).
Across the $30$ eligible templates, stylometric representations retain $83.0$ to $89.9\%$ of their matched-control score, whereas lexical representations retain $51.2$ to $53.1\%$.
This is consistent with lexical features capturing template-specific surface patterns.
Representations based only on the $14$ coarse stylometric statistics are less sensitive, whereas the six added operation features introduce template sensitivity, as Section~\ref{sec:rq3} shows.

\begin{table}[t]
\centering\small
\setlength{\tabcolsep}{4pt}
\begin{tabular}{@{}lccc@{}}
\hline
\textbf{Representation} & \textbf{Control} & \textbf{Held out} & \textbf{Retention} \\
\hline
\textsc{stylometry-final} & .290 & .261 & 89.9\% \\
\textsc{stylometry-paired} & .339 & .281 & 83.0\% \\
\textsc{word+char} & .617 & .316 & 51.2\% \\
\textsc{edit-token} & .642 & .341 & 53.1\% \\
\hline
\textit{gap} & .304 & .060 & 19.8\% \\
\hline
\end{tabular}
\caption{Template-disjoint evaluation: macro-$F_1$ under a matched control, with one template held out, and the retained fraction. The final row is the \textsc{edit-token}---\textsc{stylometry-paired} gap, with $95\%$ intervals $[.297,.310]$ and $[.055,.065]$. The experiment scores $47{,}449$ edits over $7$ categories.}
\label{tab:prompt}
\end{table}

Template holdout lowers both representations' scores and narrows the margin between them. Under the matched control, \textsc{edit-token} exceeds \textsc{stylometry-paired} by $0.304$ macro-$F_1$; under template holdout, the same comparison on the same rows is $0.060$.
\textsc{edit-token} remains better, but its apparent advantage is about five times smaller under transfer.

\subsubsection{Uncertainty Across Templates}
Because this conclusion concerns unseen templates, we also treat the $30$ templates themselves as clusters.
Transfer varies substantially across them: recall of the held-out template's category ranges from $.004$ to $.950$ for \textsc{edit-token} and from $.052$ to $.877$ for \textsc{stylometry-paired}.

\begin{table}[t]
\centering\footnotesize
\setlength{\tabcolsep}{2pt}
\begin{tabular}{@{}lcc@{}}
\hline
\textbf{Representation} & \textbf{Held out} & \textbf{Retention} \\
\hline
\textsc{sty.-final} & $.261\;[.196,.292]$ & $89.9\%\;[67.5,100.6]$ \\
\textsc{sty.-paired} & $.281\;[.213,.310]$ & $\mathbf{83.0\%}\;[62.9,91.7]$ \\
\textsc{word+char} & $.316\;[.235,.357]$ & $51.2\%\;[38.1,57.9]$ \\
\textsc{edit-token} & $\mathbf{.341}\;[.253,.389]$ & $53.1\%\;[39.5,60.5]$ \\
\hline
\end{tabular}
\caption{Template-disjoint scores with $95\%$ template-cluster bootstrap intervals. Point estimates pool all $30$ held-out templates. Intervals may exceed $100\%$ because the matched-control denominator is held fixed while held-out templates are resampled.}
\label{tab:tplboot}
\end{table}

Using pooled predictions as point estimates and a template-cluster bootstrap for uncertainty, the held-out \textsc{edit-token}---\textsc{stylometry-paired} gap is $.060$ $[.015,.100]$, and \textsc{stylometry-paired} retains $29.9$ percentage points more of its matched-control score than \textsc{edit-token}, $[19.1,37.1]$.
The intervals are substantially wider than the source-cluster intervals but preserve both conclusions; Table~\ref{tab:tplboot} gives the representation-level intervals, and Appendix~\ref{app:tplboot} gives the full procedure.

\subsubsection{Category-Level Effects}
\begin{figure}[t]
\centering
\includegraphics[width=\columnwidth]{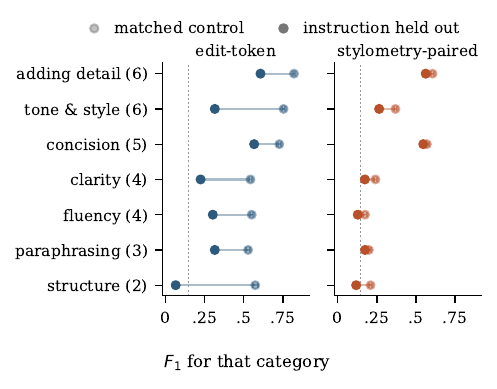}
\caption{Per-category $F_1$ under a matched control and template holdout, with $95\%$ source-cluster bootstrap intervals. Parentheses give templates per category; the dotted line is the $1/K$ reference level.}
\label{fig:percat}
\end{figure}

The aggregate result also hides one informative failure.
\emph{Structure and organisation}, the only category with two templates, falls from $.573$ $[.557,.588]$ to $.063$ $[.055,.071]$ for \textsc{edit-token} when one template is held out, below the $.143$ reference level.
Figure~\ref{fig:percat} gives per-category scores for every category, and Table~\ref{tab:structure} in Appendix~\ref{app:percat} shows where the structure errors go: correct predictions fall from $59.1\%$ to $5.7\%$, while \emph{fluency and flow} predictions rise from $6.7\%$ to $31.2\%$.
The two structure templates request different operations, one asking for transitions between related ideas and the other for a beginning, middle, and end, so withholding the first leaves its transitional vocabulary readily confused with fluency edits.

Across the other categories, \textsc{edit-token} retention ranges from $41\%$ for \emph{clarity} to $78\%$ for \emph{concision}, with no reliable relation to template count (Spearman $\rho=0.18$, $p=0.74$, excluding structure).
\textsc{stylometry-paired} declines more evenly across these six categories, from $72\%$ to $96\%$.

\subsection{Encoder Evaluation}
\label{sec:crossencoder}

We repeat the comparison with \textsc{deberta-v3-base} \citep{he2021debertav3}: \textsc{cross-encoder} receives $(x_h,x_e)$ and \textsc{single-encoder} receives only $x_e$, with identical architecture, splits, hyperparameters, and seed.
Both have a $512$-token limit, so the pair model sees less of $x_e$ and tests access to both documents rather than an explicit $\ominus$ operator.

Each of six runs simultaneously withholds one template per category: about $23\%$ of training rows, and together they cover all $30$ eligible templates.
The matched control uses the same source partition and within-category subsampling to match training size; the three inexpensive baselines are refit on these splits, and all systems use identical test rows.
Table~\ref{tab:crossenc} is therefore internally comparable but not directly comparable with Table~\ref{tab:prompt}.

The pair model gains $+.037$ $[.032,.043]$ macro-$F_1$ under the control and $+.039$ $[.032,.045]$ under holdout.
It is most accurate in both conditions, but its $60.1\%$ retention is close to \textsc{edit-token}'s $59.5\%$; their $+0.6$-point difference has interval $[-0.4,+1.6]$.

\begin{table}[t]
\centering\small
\setlength{\tabcolsep}{4pt}
\begin{tabular}{@{}lccc@{}}
\hline
\textbf{Representation} & \textbf{Control} & \textbf{Held out} & \textbf{Retention} \\
\hline
\textsc{stylometry-paired} & .339 & .276 & $\mathbf{81.5\%}$ \\
\hline
\textsc{cross-encoder} & \textbf{.709} & \textbf{.426} & $60.1\%$ \\
\textsc{edit-token} & .629 & .374 & $59.5\%$ \\
\hline
\textsc{single-encoder} & .672 & .388 & $57.7\%$ \\
\textsc{word+char} & .603 & .343 & $56.9\%$ \\
\hline
\end{tabular}
\caption{Simultaneous template-holdout evaluation: six runs cover all $30$ templates and produce $22{,}182$ test predictions. The top and middle blocks access the transformation; hand-crafted stylometry is separated from the neural and lexical systems. The bottom block sees only the finished text. Retention intervals are $[80.1,82.7]$, $[59.2,60.9]$, $[58.5,60.3]$, $[56.9,58.5]$, and $[56.0,57.9]$.}
\label{tab:crossenc}
\end{table}

Among the neural and lexical systems, retention tracks access to the transformation more closely than capacity: \textsc{cross-encoder} and \textsc{edit-token} do not separate at $95\%$, nor do the final-text-only \textsc{single-encoder} and \textsc{word+char}.
Both transformation-aware systems retain more than \textsc{single-encoder}: \textsc{cross-encoder} by $+2.4$ $[+1.6,+3.3]$ points and \textsc{edit-token} by $+1.8$ $[+0.8,+2.8]$.
Stylometry retains $21$ to $25$ points more than the other systems, so information access is not the only determinant of template sensitivity.

\subsection{Template-Invariant Gains}
\label{sec:rq3}

If \textsc{edit-token} won only by exposing a sharper template signature, its advantage would vanish under holdout.
Instead, lexical gain is $+0.0252$ under the control and $+0.0253$ under holdout ($100.5\%$ retention), even as both representations lose accuracy; stylometric gain falls from $+0.0484$ to $+0.0201$ ($41.5\%$).

\paragraph{Stylometric ablation.}
The stylometric drop comes from its six operation features (Table~\ref{tab:ablation}).
The dimension-matched \textsc{deltas-only} variant gains $+.030$ $[.024,.037]$ under the control and $+.027$ $[.021,.033]$ under holdout, whereas adding the operation features contributes $+.018$ $[.014,.022]$ and $-.007$ $[-.010,-.004]$, respectively.
Thus, the operation features hurt transfer and \textsc{deltas-only} is stronger under holdout.

\begin{table}[t]
\centering\small
\setlength{\tabcolsep}{4pt}
\begin{tabular}{@{}lccc@{}}
\hline
\textbf{Stylometric variant} & \textbf{$k$} & \textbf{Control} & \textbf{Held out} \\
\hline
\textsc{final} (baseline) & 14 & .290 & .261 \\
\textsc{deltas-only} & 14 & .321 & \textbf{.288} \\
\textsc{paired} (deltas + ops) & 20 & \textbf{.339} & .281 \\
\textsc{ops-only} & 6 & .252 & .219 \\
\hline
\multicolumn{4}{@{}l}{\textit{gain over} \textsc{final}} \\
\quad \textsc{deltas-only} & & $+.030$ & $+.027$ \\
\quad \textsc{paired} & & $+.048$ & $+.020$ \\
\quad \textit{ops increment} & & $+.018$ & $\mathbf{-.007}$ \\
\hline
\end{tabular}
\caption{Dimension-matched ablation on the same rows as Table~\ref{tab:prompt}; $k$ is the feature count. The ops increment is \textsc{paired} minus \textsc{deltas-only}.}
\label{tab:ablation}
\end{table}

\paragraph{Complementarity.}
Although overall disagreement falls under holdout, \textsc{stylometry-paired} is uniquely correct on $5.4\%$ $[5.2\%,5.7\%]$ of control instances and $10.7\%$ $[10.4\%,11.0\%]$ under transfer.
These are $16.7\%$ and $17.6\%$ of \textsc{edit-token}'s errors, so proportional recovery is stable while the absolute oracle headroom doubles to $10.7$ points; Appendix~\ref{app:complement} gives the decomposition.

\subsection{Transfer and Robustness}
\label{sec:robust}

The transformation advantage holds across the remaining transfer axes.
It survives training on two editing models and testing on the third, with all nine paired gains remaining positive.
The stylometric and lexical gains shrink when \texttt{gpt-oss-120B} is held out because its grammar edits are unusually recognisable from the final text, whereas the embedding gain remains comparable across the three held-out models.
The transformation view helps most for smaller edits: from the smallest to largest within-category edit-size tercile, lexical gain falls from $+.070$ to $+.003$, whose interval includes zero, while stylometric gain falls from $+.074$ to $+.027$ but remains positive.
Under leave-one-domain-out evaluation, four of five gains exceed their matched controls.
Appendix~\ref{app:robustness} gives the full editing-model, edit-magnitude, domain, pilot-size, and parse-depth results.

\section{Conclusion}

We asked whether an AI edit is better described by the document it produced or by the change that produced it, and found that the change wins.
The advantage holds in all three feature families at full corpus with intervals excluding zero, and it reappears when the same contrast is run with a fine-tuned $184$M-parameter encoder that sees less of the edited text than its final-text counterpart; it is small in absolute terms but consistent across representations that share nothing in construction.

The second finding concerns how this area evaluates itself: AI-editing corpora are assembled by applying a finite inventory of instruction templates to a pool of documents, so source-disjoint evaluation can keep documents separate while still placing the same templates on both sides of the partition.
Closing that channel costs lexical representations half of their performance, leaves hand-crafted stylometry comparatively intact, and reduces the measured \textsc{edit-token}--\textsc{stylometry-paired} gap to about one fifth of its matched-control size.
The inflation is not uniform across representations, so the protocol changes what a benchmark rewards and not only the numbers it prints: within the stylometric family it reverses which variant is stronger, \textsc{paired} leading under the standard protocol and the smaller \textsc{deltas-only} leading once a template is held out.
The ordering between families is stable, so this is a change in margin and in within-family ranking rather than a reversal of which family to prefer.

The two findings are separable, which is what makes the first one useful.
The lexical transformation gain is $+0.0252$ under the matched control and $+0.0253$ with a template held out, and four of five gains grow under domain transfer, so whatever the transformation captures, it is not the template that produced the edit.
Among the four neural and lexical systems in the encoder comparison, retention aligns more closely with access to the transformation than with model size.
This pattern does not extend uniformly to stylometry: its added operation features are template-sensitive, although \textsc{stylometry-paired} still retains $21$ to $25$ points more than those systems.
Although the representations disagree less under template holdout, the absolute oracle headroom over \textsc{edit-token} doubles from $5.4$ to $10.7$ accuracy points, making their combination under the same leakage controls a concrete direction for future work.

\section*{Limitations}

\paragraph{A single corpus.}
All of our evidence comes from one dataset.
This reflects a constraint of the field rather than a choice: the released revision corpora surveyed by \citep{lan2026survey} contain human revisions, and to our knowledge GEN is the only released corpus pairing human source documents with AI edits under labelled instructions.
We therefore cannot separate whether template leakage is a property of the task or of how this particular corpus was generated, and we do not claim the former.
The corpus is English-only, skewed toward long-form text, and its $31$ instruction templates are one design among many; with one template per category there would be nothing to hold out, and with more the diagnostic would be less brittle.
Every document in it is AI-edited, so nothing here distinguishes AI editing from ordinary human revision; that contrast would require a matched human-revision corpus over the same sources.

\paragraph{An instrumental task.}
Predicting which of eight categories produced an edit is a yardstick for comparing representations rather than a deployable capability.
Absolute performance is modest throughout: $.649$ against a $.125$ reference level in distribution, and $.341$ against $.143$ under template holdout.
This is adequate for the comparisons we draw and would not be adequate for a detector.

\paragraph{Coverage of the transfer experiments.}
Two transfer axes are measured less completely than domain transfer.
Leave-one-domain-out covers all eight representations, whereas the one-template-at-a-time experiment covers four.
Rotating over $30$ templates and three source folds requires $90$ fits per representation: $30$ times the three fits used by its matched control, so the sentence-embedding pair is absent from this comparison.
Thirty templates is also a small number of clusters from which to generalise to unseen templates, and the template-level intervals in Appendix~\ref{app:tplboot} are correspondingly wide.
The editing-model experiment trains on two models and tests on the third without a control that fixes training-set size and composition.
We therefore report paired gains on that axis, which compare two representations on identical held-out rows, and deliberately not retention ratios, which would compare against a baseline trained on different data.

\paragraph{Estimator scope.}
Most comparisons hold a linear classifier fixed within each contrast, which isolates the representation.
Section~\ref{sec:crossencoder} relaxes this and both results hold, but that is one architecture at $184$M parameters under one holdout design: we have not varied scale or model family, nor repeated the domain and editing-model transfers under a fine-tuned model.
We also report no prompted language-model baseline, which could not memorise the template inventory at all and would therefore bound the difficulty of the task from a direction our design cannot reach.
Finally, we show that the six operation features as a block make the stylometric gain template-sensitive, but not which of the six is responsible.

\section*{Ethical Considerations}

The task we study is instrumental: edit-category prediction is a yardstick for comparing representations, not a system we propose deploying.
That distinction matters, because the application the task most obviously suggests: deciding whether and how a model edited a document, is consequential for the people it would be applied to.
Absolute performance here is modest, $.649$ macro-$F_1$ in distribution against a $.125$ reference level and $.341$ against $.143$ once an instruction template is held out.
Accuracy at that level should not inform a decision about an individual, and we do not recommend these representations for academic-integrity enforcement or comparable uses.

The risk would not fall evenly.
Detectors for machine-generated text are known to misfire more often on writing by non-native English speakers, and our corpus is English-only, so we have no evidence about how these representations behave across writer populations.
Editing assistants are also, for many writers, an accessibility tool; a system that flags their use penalises the people who benefit from them most.

We use the GEN corpus as publicly released, without attempting to identify the authors of the underlying documents, and report only aggregate results.
Our experiments comprise the CPU-based representation comparisons and $24$ encoder fine-tuning runs conducted without GPU acceleration.

\bibliography{reference}

\clearpage
\appendix
\section*{Appendix}
\section{The Released \texttt{edit\_ratio} Field}
\label{app:ratio}

GEN releases an \texttt{edit\_ratio} field with every edit, and the magnitude analysis in Appendix~\ref{app:robustness} stratifies on it.
The name suggests a word-level measure, but no token-level definition we tried reproduces the stored values.
We therefore reconstructed the field under seven candidate definitions, computed on all $273{,}418$ edits from the released $x_h$ and $x_e$, and compared each with the stored value (Table~\ref{tab:ratio}).

The field is character-level.
Writing $L(\cdot,\cdot)$ for Levenshtein distance over raw characters and $|\cdot|$ for string length,
\begin{equation}
\texttt{edit\_ratio} \;=\; 100 \cdot \frac{L(x_h, x_e)}{\max(|x_h|,\, |x_e|,\, 1)} .
\label{eq:ratio}
\end{equation}
This reaches Pearson $r=0.998$ and reproduces the stored two-decimal value exactly on $57.4\%$ of rows, with mean absolute error $0.19$ and median absolute error $0.004$ on a $0$--$100$ scale.
The closest token-level alternative, Levenshtein distance over the sequence of \texttt{\textbackslash b\textbackslash w+\textbackslash b} tokens normalised the same way, reaches $r=0.967$ with mean absolute error $10.4$ and reproduces $0.03\%$ of rows.
The companion field released as \texttt{word\_ratio} is also character-level, computed over lowercased regex tokens joined with spaces rather than over a token sequence.

We report Equation~\ref{eq:ratio} as recovered rather than verified line by line.
Agreement is close but not exact: $96.0\%$ of rows fall within $1.0$ of the stored value, while the largest absolute error is $52.8$, so a small tail of rows is not explained by any candidate we tested.
The audit is pinned to upstream commit \texttt{28e91fb} of the GEN release repository, and we record SHA-256 hashes of the two source files it reads.
Because we use the field only to sort edits into within-category terciles, the residual tail does not affect the magnitude analysis: the terciles are unchanged under either of the two best-fitting definitions.

\begin{table}[t]
\centering\small
\setlength{\tabcolsep}{3pt}
\begin{tabular}{@{}lccc@{}}
\hline
\textbf{Definition} & $r$ & \textbf{MAE} & \textbf{Exact} \\
\hline
character, $\max$-normalised & $.998$ & $\mathbf{0.19}$ & $\mathbf{57.4\%}$ \\
character, whitespace-joined & $.998$ & $0.45$ & $11.1\%$ \\
character, regex-joined (\texttt{word\_ratio}) & $.995$ & $1.88$ & $0.07\%$ \\
character, source-normalised & $.605$ & $11.09$ & $35.5\%$ \\
token, $\max$-normalised & $.967$ & $10.43$ & $0.03\%$ \\
token, source-normalised & $.668$ & $21.26$ & $0.02\%$ \\
token, whitespace-split & $.958$ & $15.65$ & $0.01\%$ \\
\hline
\end{tabular}
\caption{Candidate reconstructions of \texttt{edit\_ratio}; \emph{exact} denotes agreement with the stored two-decimal value. The first row fits best, and the third corresponds to \texttt{word\_ratio}.}
\label{tab:ratio}
\end{table}

\section{Implementation Details}
\label{app:impl}

All experiments use seed $42$.
Bootstrap intervals resample the $980$ source documents with $2{,}000$ replicates. Experiments used Python 3.9.18. TF--IDF representations and classical estimators were implemented with scikit-learn 1.6.1. Encoder experiments used Transformers 4.44.2 and PyTorch 2.8.0.
No hyperparameter search was performed: the settings below were fixed before the experiments and are shared by every representation within a family.

\paragraph{Fitting.}
Every split constructs fresh vectorisers and transformers and fits them on its training rows only, then applies them unchanged to the held-out rows.
Source-disjointness and template holdout are asserted before each fit: the training and test source sets are checked to be disjoint, the held-out template is checked to be absent from training, and its category is checked to remain present.
Sentence embeddings come from a frozen pretrained encoder and are never fitted on GEN.
The dimensions in Table~\ref{tab:reps} are the \texttt{max\_features} caps, which every training fold reaches; per-fold counts are identical across folds.

\paragraph{Classical estimators.}
Sparse representations use \texttt{LinearSVC} with $C=1.0$, balanced class weights, and \texttt{max\_iter} $=5{,}000$.
Stylometric representations use logistic regression with $C=1.0$, the \texttt{lbfgs} solver, balanced class weights, and \texttt{max\_iter} $=4{,}000$, preceded by median imputation with missingness indicators and standardisation.
No missing values occur in the reported stylometric inputs, so the indicators add no columns.
Neural embeddings use the same logistic-regression settings without imputation or standardisation.

\paragraph{Vocabularies.}
All three TF-IDF vectorisers use sublinear term frequency.
\textsc{word} uses word unigrams and bigrams, lowercased with accent stripping, $\text{min\_df}=3$, $\text{max\_df}=0.995$, and at most $100{,}000$ features.
\textsc{char} uses \texttt{char\_wb} $n$-grams of lengths $3$ to $5$, $\text{min\_df}=3$, and at most $150{,}000$ features.
\textsc{edit-token} splits on whitespace without lowercasing so that operation tags remain distinct, uses unigrams and bigrams, $\text{min\_df}=2$, and at most $100{,}000$ features.
Neural representations use $384$-dimensional \texttt{all-MiniLM-L6-v2} embeddings; a source embedding is computed once and reused for all edits derived from that source.

\paragraph{Encoder.}
Both encoder arms fine-tune \texttt{microsoft/deberta-v3-base} for $2$ epochs at learning rate $2\times10^{-5}$, batch size $16$ without gradient accumulation, AdamW with weight decay $0.01$ excluding bias and LayerNorm parameters, a linear schedule with $6\%$ warmup, gradient clipping at norm $1.0$, and mixed precision.
Inputs are capped at $512$ tokens: the pair model truncates the longer of the two documents first, and the single-input model truncates $x_e$.
The encoder protocol uses the $47{,}449$ eligible edits obtained after sampling $50$ edits per source document.
In run $r$, one template from each of the seven categories is held out, and testing uses only rows that both use a held-out template and belong to source fold $r \bmod 3$.
The six test sets contain $3{,}741$, $3{,}644$, $3{,}680$, $3{,}729$, $3{,}693$, and $3{,}695$ instances, totalling $22{,}182$ test predictions.

\paragraph{Reference levels.}
Because edit categories are represented in proportion to their template counts, the expected macro-$F_1$ of a classifier predicting uniformly at random is not $1/K$.
Taking precision to equal the class prior and recall to equal $1/K$, that expectation is $.118$ for the $8$-category task and $.139$ for the $7$-category template-holdout task, against $1/K$ reference levels of $.125$ and $.143$.
The \textsc{Model} task has three exactly balanced classes, so its reference level of $.333$ is also the uniform-random expectation.
We quote $1/K$ in the text because it is the conventional reference point, and every comparison we draw holds under either value.

\section{Feature Definitions}
\label{app:features}

Table~\ref{tab:featuredefs} defines the $20$ dimensions of \textsc{stylometry-paired}.
The first block is the $14$ surface statistics of \citep{shan2026aiwriters}, which \textsc{stylometry-final} computes on $x_e$ and \textsc{stylometry-paired} enters as shape deltas.
The $\Delta$ column gives the delta form: \emph{raw} for the six features already bounded in $[0,1]$, and \emph{prop.} for the remaining eight, where the delta is $(f(x_e)-f(x_h))/\max(|f(x_h)|,\epsilon)$ clipped to $[-5,5]$.
The second block contains six additional change features: five are alignment-based, while connective increase is computed from document-level counts.
Token counts use the pattern \texttt{{\textbackslash}b{\textbackslash}w+{\textbackslash}b} on lowercased text, and $\mathcal{C}$ denotes the multiset of inserted and deleted tokens.

\begin{table*}[t]
\centering\small
\begin{tabular}{@{}llp{0.60\textwidth}@{}}
\hline
\textbf{Feature} & \textbf{$\Delta$} & \textbf{Definition} \\
\hline
lexical diversity     & raw   & distinct tokens / tokens \\
lexical density       & raw   & alphabetic non-stopword tokens / tokens \\
percent long words    & raw   & alphabetic tokens longer than six characters / tokens \\
percent vowels        & raw   & vowel characters / characters \\
percent consonants    & raw   & consonant characters / characters \\
percent punctuation   & raw   & punctuation characters / characters \\
entropy               & prop. & $-\sum_t p_t \log_2 p_t$ over the token unigram distribution \\
burstiness            & prop. & standard deviation / mean of token frequency counts \\
num.\ words           & prop. & token count \\
num.\ sentences       & prop. & sentence count \\
avg.\ sentence length & prop. & tokens / sentences \\
parse-tree depth      & prop. & mean dependency-tree depth over sentences \\
Gunning Fog           & prop. & Gunning Fog readability index \\
Linsear Write         & prop. & Linsear Write readability index \\
\hline
insertion share       & ---   & inserted tokens / $|\mathcal{C}|$ \\
deletion share        & ---   & deleted tokens / $|\mathcal{C}|$ \\
function-word share   & ---   & stopwords in $\mathcal{C}$ / (stopwords $+$ alphabetic non-stopwords in $\mathcal{C}$) \\
locality span         & ---   & (last $-$ first changed source position $+\,1$) / source tokens \\
touched deciles       & ---   & distinct source-length deciles containing a changed position, / $10$ \\
connective increase   & ---   & $\max(0,\, c(x_e)-c(x_h))$ / sentences in $x_e$, where $c(\cdot)$ counts occurrences of $16$ fixed discourse connectives \\
\hline
\end{tabular}
\caption{The $20$ dimensions of \textsc{stylometry-paired}. A \emph{replace} contributes its source tokens as deletions and its target tokens as insertions, so the insertion and deletion shares sum to one.}
\label{tab:featuredefs}
\end{table*}

\section{Template-Level Uncertainty}
\label{app:tplboot}

The intervals reported elsewhere resample source documents and treat the $30$ instruction templates as fixed.
Because our central claims concern transfer to templates that were not seen in training, the templates are themselves a unit of variation, and this appendix reports that variation directly.
Both analyses reuse the stored predictions of the template-disjoint experiment, so no model is refitted.

Transfer varies widely from one held-out template to the next.
Recall of the held-out template's own category ranges from $.004$ to $.950$ for \textsc{edit-token}, with mean $.392$ and standard deviation $.296$, and from $.052$ to $.877$ for \textsc{stylometry-paired}, with mean $.329$ and standard deviation $.264$.
A single held-out template is therefore a poor estimate of template transfer, and the aggregate figures in Section~\ref{sec:leak} average over a strongly heterogeneous set.

Table~\ref{tab:tplboot} repeats the evaluation with a cluster bootstrap over templates.
Each of $2{,}000$ replicates resamples the $30$ held-out templates with replacement, pools their predictions, and recomputes macro-$F_1$, with the matched control held fixed.
Intervals are substantially wider than under the source-document bootstrap, reflecting uncertainty across only $30$ heterogeneous templates rather than $980$ source documents.
Both conclusions that depend on template transfer survive, as reported in Section~\ref{sec:leak}.
We keep the pooled value as the point estimate because templates contribute unequal numbers of edits, which shifts the bootstrap mean slightly downward.

\section{Per-Category Scores under Template Holdout}
\label{app:percat}

Figure~\ref{fig:percat} gives per-category $F_1$ under the matched control and template holdout for the seven categories that can be held out; \emph{grammar and mechanics} has a single template and is excluded.
The loss is uneven across categories.
Across the six categories other than \emph{structure and organisation}, \textsc{edit-token} retains between $41\%$ (\emph{clarity}) and $78\%$ (\emph{concision}) of its control score, whereas \textsc{stylometry-paired} retains between $72\%$ and $96\%$. \emph{Structure and organisation} is the clearest outlier: \textsc{edit-token} retains only $11\%$, and both representations fall below the $.143$ reference level for this category.
Retention is not explained by how many templates a category has: excluding structure, the Spearman correlation between template count and \textsc{edit-token} retention is $\rho=0.18$ with $p=0.74$.

Table~\ref{tab:structure} decomposes the predictions for true \emph{structure and organisation} edits, the category whose retention collapses under template holdout.
Under the matched control \textsc{edit-token} recovers $59.1\%$ of structure edits; with one of the two structure templates held out it recovers $5.7\%$, and the lost mass does not disperse evenly.
\emph{Fluency and flow} absorbs the largest share, rising from $6.7\%$ to $31.2\%$, with \emph{clarity} and \emph{adding detail} taking much of the remainder.
This is the signature of a representation that has learned one template's vocabulary rather than the operation behind it: transitional phrases inserted to join related ideas look like fluency repairs once the template that requested them is unseen.
\textsc{stylometry-paired} moves in the same direction but with a much flatter profile, from $26.9\%$ to $14.7\%$, spreading its errors across all six alternatives.
This is consistent with features that are less tied to a template's specific vocabulary, even though the operation features themselves remain template-sensitive.

\begin{table}[t]
\centering\small
\setlength{\tabcolsep}{4pt}
\begin{tabular}{@{}lcccc@{}}
\hline
 & \multicolumn{2}{c}{\textbf{EDIT-TOKEN}} & \multicolumn{2}{c}{\textbf{STY.-PAIRED}} \\
\textbf{Predicted as} & \textbf{Control} & \textbf{Held out} & \textbf{Control} & \textbf{Held out} \\
\hline
\emph{structure} (correct) & .591 & \textbf{.057} & .269 & .147 \\
\emph{fluency and flow} & .067 & \textbf{.312} & .099 & .151 \\
\emph{clarity} & .100 & .210 & .111 & .136 \\
\emph{adding detail} & .080 & .151 & .113 & .133 \\
\emph{concision} & .074 & .117 & .125 & .126 \\
\emph{tone and style} & .048 & .084 & .160 & .173 \\
\emph{paraphrasing} & .038 & .068 & .122 & .134 \\
\hline
\end{tabular}
\caption{Predicted labels for true \emph{structure and organisation} edits; the first row is recall. Under holdout, \textsc{edit-token} redirects the largest share of missed structure edits to \emph{fluency and flow}.}
\label{tab:structure}
\end{table}

\section{Instance-Level Complementarity}
\label{app:complement}

\begin{figure}[t]
\centering
\includegraphics[width=\columnwidth]{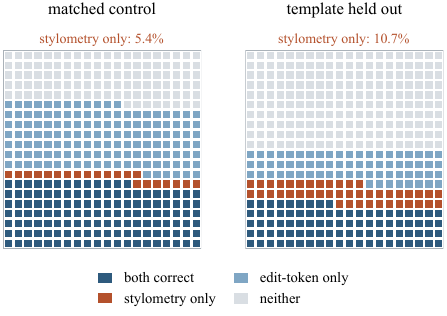}
\caption{Instance-level complementarity of \textsc{edit-token} and \textsc{stylometry-paired} on $47{,}449$ edits. Each panel contains $400$ tiles, so areas approximate the exact shares reported in the text. All $95\%$ source-cluster intervals are within $\pm.05$.}
\label{fig:complement}
\end{figure}

Figure~\ref{fig:complement} decomposes predictions by which representation gets each instance right.
The two representations do not simply rank the same instances.

Under the matched control, \textsc{stylometry-paired} is uniquely correct on $5.4\%$ of all test instances.
Under template holdout, this share increases to $10.7\%$; the two intervals, $[5.2\%,5.7\%]$ and $[10.4\%,11.0\%]$, do not overlap.
The share of instances that both representations classify correctly falls from $33.2\%$ to $22.2\%$, while the share that both classify incorrectly rises from $26.9\%$ to $50.1\%$.
An oracle able to select the correct prediction from either representation would reach $49.9\%$ accuracy under template holdout, compared with $39.2\%$ for \textsc{edit-token} alone.
That $10.7$-point headroom is the clearest evidence we have that the hand-crafted and lexical families encode partly different information, and it is why we regard combining them as the most concrete direction these results indicate.

\section{Transfer and Robustness}
\label{app:robustness}

The two transfer conditions behave differently.
Domain holdout costs every representation roughly the same tenth of its score, from $87.5\%$ to $92.5\%$, and does not reorder the families.
Template holdout separates them: the two stylometric representations retain $83.0\%$ and $89.9\%$, whereas the two lexical representations retain $51.2\%$ and $53.1\%$.
A representation can therefore be robust to a change of subject matter and fragile to a change in the instruction that produced the edit, and only the second shift is invisible to a standard source-disjoint split.

Table~\ref{tab:domains} reports macro-$F_1$ on each held-out domain for the strongest lexical and stylometric representations.
\textsc{story\_generation} is the hardest target for both, and the spread across domains is wider for \textsc{edit-token} ($.106$) than for \textsc{stylometry-paired} ($.072$), which is consistent with lexical features relying more on surface regularities that differ by genre.
The ordering of the two representations is unchanged in every domain.

\begin{table}[t]
\centering\small
\setlength{\tabcolsep}{5pt}
\begin{tabular}{@{}lcc@{}}
\hline
\textbf{Held-out domain} & \textsc{edit-token} & \textsc{sty.-paired} \\
\hline
\textsc{arxiv}             & .647 & .309 \\
\textsc{reddit}            & .613 & .308 \\
\textsc{wikipedia}         & .594 & .285 \\
\textsc{wikihow}           & .586 & .303 \\
\textsc{story\_generation} & .541 & .236 \\
\hline
spread                     & .106 & .072 \\
\hline
\end{tabular}
\caption{Macro-$F_1$ on each held-out domain, \textsc{Category}, full corpus.}
\label{tab:domains}
\end{table}

\begin{figure}[t]
\centering
\includegraphics[width=\columnwidth]{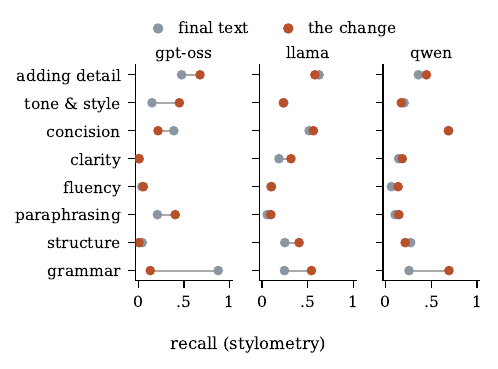}
\caption{Per-category recall with each editing model held out. Grammar reverses only for \texttt{gpt-oss-120B}.}
\label{fig:modelcat}
\end{figure}

The transformation advantage also transfers across editing models.
When training on two models and testing on the third, all nine paired gains are positive (Table~\ref{tab:models}).
When \texttt{gpt-oss-120B} is held out, the gains are sharply smaller for the stylometric and lexical pairs, at roughly one quarter of the gains for the other models, but only modestly smaller for the embedding pair.
Five of the six comparisons involving \texttt{gpt-oss-120B} separate it from the other held-out models at $95\%$.
The largest reversal occurs for grammar: when \texttt{gpt-oss-120B} is held out, grammar edits are more recognisable from the final text than from the change ($.875$ versus $.131$ for stylometry and $.358$ versus $.088$ for lexical features).
For the stylometric pair, the usual ordering holds for grammar when \texttt{llama} or \texttt{qwen} is held out ($.245 \to .541$ and $.254 \to .691$).
This suggests that \texttt{gpt-oss-120B} leaves a distinctive final-text trace for grammar corrections even when its local edit operations look generic.
Figure~\ref{fig:modelcat} shows that the grammar reversal occurs for \texttt{gpt-oss-120B}, but not for the other two held-out models.

\begin{table}[t]
\centering\small
\setlength{\tabcolsep}{4pt}
\begin{tabular}{@{}lccc@{}}
\hline
\textbf{Contrast} & \textbf{gpt-oss} & \textbf{llama} & \textbf{qwen} \\
\hline
\textsc{sty.-final} $\to$ \textsc{paired} & $+.013$ & $+.060$ & $+.048$ \\
\textsc{w+c} $\to$ \textsc{edit-token} & $+.015$ & $+.055$ & $+.054$ \\
\textsc{final-emb.} $\to$ \textsc{emb.-diff.} & $+.040$ & $+.052$ & $+.044$ \\
\hline
\end{tabular}
\caption{Transformation gain with each editing model held out. All nine intervals exclude zero; when \texttt{gpt-oss-120B} is held out, the stylometric and lexical gains are attenuated.}
\label{tab:models}
\end{table}

\begin{figure}[t]
\centering
\includegraphics[width=\columnwidth]{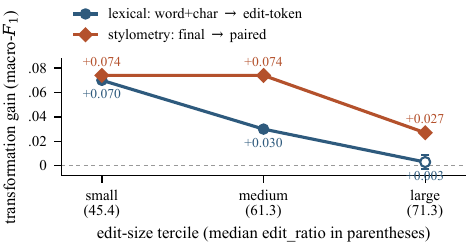}
\caption{Transformation gain by within-category edit-size tercile. Parentheses give the median \texttt{edit\_ratio}. The error bar marks the lexical interval $[-.003,.009]$ for the largest edits, the only interval that includes zero; all other intervals exclude zero.}
\label{fig:magnitude}
\end{figure}

The transformation view provides its largest gains for relatively smaller edits within each category. Figure~\ref{fig:magnitude} visualises the full within-category edit-size results summarised in Section~\ref{sec:robust}.
Within-category stratification strengthens the lexical small-minus-large contrast from $+.060$ pooled to $+.067$.

The advantage also survives domain transfer.
Four of five transformation gains are larger under leave-one-domain-out evaluation than under their matched controls, reaching $1.35\times$ for the character-$n$-gram contrast; only the stylometric gain decreases, to $0.86\times$ (Table~\ref{tab:domaingain}).
All ten intervals exclude zero.

\begin{table}[t]
\centering\small
\setlength{\tabcolsep}{4pt}
\begin{tabular}{@{}lccc@{}}
\hline
\textbf{Contrast} & \textbf{Control} & \textbf{Unseen} & \textbf{Retention} \\
\hline
\textsc{sty.-final} $\to$ \textsc{paired} & $+.057$ & $+.049$ & $0.86\times$ \\
\textsc{word} $\to$ \textsc{edit-tok.} & $+.035$ & $+.040$ & $1.15\times$ \\
\textsc{char} $\to$ \textsc{edit-tok.} & $+.053$ & $+.072$ & $1.35\times$ \\
\textsc{w+c} $\to$ \textsc{edit-tok.} & $+.035$ & $+.046$ & $1.32\times$ \\
\textsc{f-emb.} $\to$ \textsc{emb.-diff.} & $+.058$ & $+.063$ & $1.09\times$ \\
\hline
\end{tabular}
\caption{Transformation gain under leave-one-domain-out transfer versus its matched control. All ten intervals exclude zero.}
\label{tab:domaingain}
\end{table}

The pilot sampled $20$ edits from each domain, editing-model, category, and target-ratio combination using seed $42$, yielding $7{,}200$ edits; excluding the single-template category left $6{,}300$ for template holdout.
Lexical retention is stable from this pilot to the $47{,}449$-edit template-transfer experiment: it changes from $51.8\%$ to $53.1\%$ for \textsc{edit-token} and from $48.7\%$ to $51.2\%$ for \textsc{word+char}.
Zeroing mean parse-tree depth, the only stylometric feature requiring a parser, changes \textsc{Category} macro-$F_1$ by only $0.0022$ for \textsc{stylometry-final} and $0.0005$ for \textsc{stylometry-paired}.
The template-transfer pattern and the stylometric--lexical comparison are therefore not artifacts of pilot size or parse depth.

\end{document}